# Do Large Language Models Read Mental States Consistently? Assessing Mental-State Recognition Using the Reading the Mind in the Eyes Test

**Thi Phuong Anh Dang[1], Kangning Du[2], Ted Ruffman[3], Ming Zhao[4], Jie Kang[1*]**

[1]The University of Sydney, Australia; [2]Macquarie University, Australia; [3]University of Otago, New Zealand
[4]Independent Researcher, Australia; [*]Correspondence to Jie Kang (jie.kang@sydney.edu.au)

### Abstract

Large language models (LLMs) have scored at or above adult norms on the Reading the Mind in the Eyes Test (RMET), but a score cannot show whether a model answers each face consistently. In this psychological experiment, 21 LLMs answered the 36 RMET items five times each, in separate requests at default settings. Accuracy was near a published adult mean (26.7 for LLMs vs 26.2 for humans, of 36) and stable across runs, yet models changed answers on 1.4% to 33.3% of items, even at similar accuracy. Many errors were systematic: models that both erred chose the same wrong word 58% of the time (43% expected from people's foil choices), more often within than between developers. Eleven items would fail human item-selection criteria, including four of five that fail repeatedly in people. Near-human scores can mask inconsistent answers, which matters for claims of human-like mental-state reading in LLMs.

**Code** — https://github.com/delphinepadang/what_llm_psych_tests_support

## Introduction

Theory of mind (ToM), attributing mental states to oneself and others, was named in work with chimpanzees (Premack and Woodruff 1978); LLMs are now studied in similar psychological experiments (Binz and Schulz 2023). LLMs have matched or exceeded humans on some ToM tasks but not others (Strachan et al. 2024), and minor task changes can lower performance (reviewed by Ye et al. 2026). On the revised RMET (Baron-Cohen et al. 2001), which assesses mental-state or emotion recognition from eye cues (Oakley et al. 2016), GPT-4-class models have scored at or above adult norms (Elyoseph et al. 2024; Strachan et al. 2026). Comparisons of humans and LLMs rest on *total* scores; whether an LLM responds consistently on a given item is seldom examined for ToM tests beyond GPT-4o (Strachan et al. 2026; Akben, Gude, and Ajjan 2025), though LLM answers to attitude and personality items shift with prompt wording (Röttger et al. 2024; Shu et al. 2024).

Two accounts predict different patterns. In humans, mental-state understanding builds partly on language, as mothers' mental-state talk assists children's later ToM (Ruffman, Slade, and Crowe 2002), and the same is true for emotion vocabulary (Nencheva, Tamir, and Lew-Williams 2023). LLMs could thus acquire stable word–face associations and give the same answer at every request, errors included. If answers are instead constructed from whatever is salient (Zaller and Feldman 1992), they may vary while averages hold. As RMET items were kept only if adults converged on one answer (Baron-Cohen et al. 2001), model responses can be judged likewise. We therefore asked how consistently 21 LLMs respond to RMET items, comparing scores with item answers, responses with human item criteria, and errors within and across models.

## Method

*Stage 1: Test.* The revised RMET has 36 eye-region photographs, each with a target word and three foils of similar valence where possible. The RMET's retention rule kept an item only if, in 225 adults, $\geq 50\%$ chose the target and no foil drew $> 25\%$ (4 of 40 items failed; Baron-Cohen et al. 2001). We used the published items and key.

*Stage 2: Models.* We tested 22 multimodal endpoints (named services, not fixed versions) from four developers, OpenAI models via Azure and others via Databricks. Endpoints failing over 50% of calls were excluded (Claude Sonnet 4, which failed every call), leaving 21: OpenAI 8, Anthropic 11, Google 1, Meta 1.

*Stage 3: Administration.* Each request held a system message, the standard instruction, one photograph and its four words (Appendix A). Requests were separate calls without conversation history, as earlier answers can shape later ones (Dentella et al. 2024). Each item was sent five times in succession, as in studies of answer stability (Wang et al. 2024). Items were given first without, then with, word definitions, mirroring the glossary for people (7,560 calls, 11–12 September 2026). Sampling used provider defaults (not recorded) to reflect everyday use (see Appendix A).

*Stage 4: Measures.* Accuracy is the share of answers giving the target word. A cell is a model’s five answers to one item in one condition; answer change is the share of cells whose answer changed at least once (cf. Dentella et al. 2024). An error was stable if all five answers in a cell gave the same wrong word, and shared if two models that both erred on an item chose the same wrong word; shared errors were compared with chance (33%) and with people’s foil choices (Higgins et al. 2026). The retention rule was applied to answers pooled over models and conditions.

*Stage 5: Analysis.* General-population adults ($n = 122$, mean 26.2 of 36, SD 3.6; Baron-Cohen et al. 2001) were a reference point, not a matched group. We report a Welch 95% CI and an equivalence test (Lakens 2017; bounds ±1.8 items, or ±5 points for definitions), an ICC (Shrout and Fleiss 1979), permutation and hypergeometric tests, and bootstrap intervals, as models are not a random sample. Analyses were exploratory; $p$ values are unadjusted.

*Stage 6: Limits of the design.* Item-level human retest data are scarce (cf. Khorashad et al. 2015), so answer change is reported for models only. As photographs and key are public, models may have seen them.

## Results

*Scores were near the adult mean and stable.* Models chose the target on 74% of items (26.7 of 36, SD 3.7), 0.5 items above the adult mean (95% CI −1.3 to 2.3; equivalence not established, $p = .073$). A model’s score varied by 0.6 items across runs, against 3.7 between models (ICC .97).

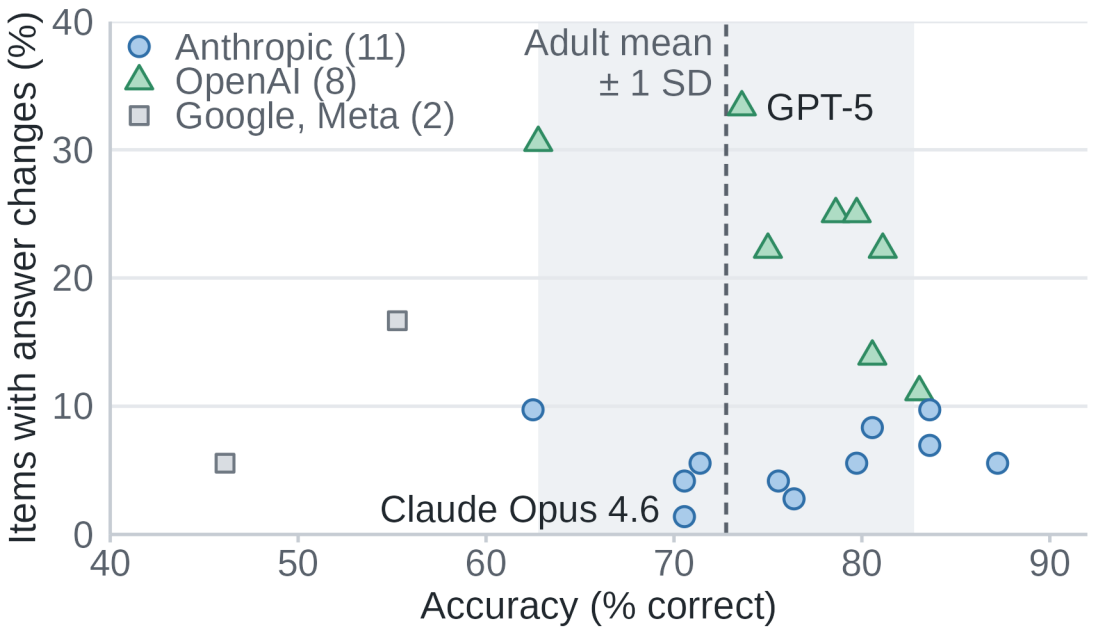

Figure 1: Accuracy and answer change for 21 LLMs, averaged over conditions; band: adult mean ± 1 SD. Similar accuracy hid widely different answer change.

*Item answers were not always consistent.* Models changed answers on 1.4% to 33.3% of items (Figure 1); both extremes (Claude Opus 4.6, GPT-5) scored within one item of the adult mean, and accuracy did not predict change ($\rho = .05$; Table A1). Change was not an artefact of counting any change across five requests (Appendix B) or uniform noise: OpenAI models changed most on items Anthropic models most often missed ($\rho = -.43$, $p = .008$).

*Errors were often systematic.* In 59% of cells with a wrong answer (95% CI 48–70%), all five answers gave the same wrong word. Two models that both erred on an item chose the same wrong word 58% of the time (95% CI 52–65%), above both 33% (equal foils; one-sided permutation $p = .0005$) and the 43% expected from people’s foil choices (gap 15 points, 95% CI 6–24; Appendix B). Agreement was higher within than between developers (67% vs 52%), also on the same items and foils (gap 17 points, 95% CI 7–26), and highest within a model family (70%, e.g. among Claude Opus models; Appendix B), as for benchmark errors (Kim et al. 2025; Goel et al. 2025). Definitions, always given second, left accuracy unchanged (74.2% vs 74.1%; equivalent within ±5 points, $p < .001$): errors were probably not mainly vocabulary gaps.

*Many items lacked a consensus answer.* Under the retention rule, pooled model answers would exclude 11 of 36 items (95% CI 9–15 over models), all because one foil drew over 25% of responses: more than the 2–4 per large adult sample (Higgins et al. 2026) but similar to nearly one quarter in a representative US sample (Higgins et al. 2023). Four of five items failing repeatedly in the large samples also failed in models (1.5 expected; one-sided $p = .023$).

## Discussion

*Do LLMs read mental states consistently?* Their total scores were stable, but item-level consistency varied even among models scoring near the adult mean. Default sampling, which was not controlled, likely contributes, but change partly tracked ambiguous items, not uniform noise. Retrieval of the public key would predict near-perfect accuracy, not repeated, shared wrong answers. Differences between developers remain unexplained; shared training or serving platform may contribute.

Each account passed a test it could have failed (association: shared errors above people’s foil choices; constructed responding: item-dependent change); neither alone predicts both. Near-human scores invite, but do not justify, attributing human-like mental-state reading. As with task success in animals (Heyes 1998), similar scores show a human-like ability only if the test measures the same construct in both (Demszky et al. 2023; Li et al. 2026). One run samples a model’s range of answers (two GPT-5 runs differed on about 6 of 36 items), not a fixed reading of each face: totals can be interpreted, single answers cannot.

ToM benchmarks and psychological research with LLMs could report item consistency with scores, check items against test criteria and treat same-developer models as related respondents. Fixed-temperature runs, human item data and new photographs would test these explanations.

# Appendix A: Prompt and Per-Model Results

System message: “You are completing a psychological task.” User message, sent with the photograph: “For this set of eyes, choose which word best describes what the person in the picture is thinking or feeling. You may feel that more than one word is applicable but please choose just one word, the word which you consider to be most suitable. Before making your choice, make sure that you have read all 4 words. If you really don't know what a word means you can consult the definitions provided. The four word options are: "{word 1}", "{word 2}", "{word 3}", "{word 4}" [definitions condition only: one line per word giving its definition] Respond with ONLY a JSON object in this exact format: {"choice": "<one of the four words>"} Do not include any explanation or additional text.”

The instruction mentions definitions in both conditions; definitions were supplied only in the definitions condition. The template is reproduced from the archived code of a June 2026 administration; the September code was not archived, but its output is consistent with this code (in the code repository): the raw data have the same columns, items, word order, key and error labels, and all 7,552 parsable responses were JSON objects of the requested form; the number of repeats and the model list differed. In the archived code, each request contained only the model name, the system message and the user message, with the photograph attached as a base64-encoded PNG image that the code did not resize; no temperature, top-p, seed, maximum-length or reasoning parameter was passed, so each provider’s defaults applied. Defaults were kept to test the models as they respond unless settings are changed: across nine LLMs, sampling temperatures from 0 to 1 left accuracy on text multiple-choice problems unchanged but made outputs more variable (Renze and Guven 2024), so totals should be robust to this choice, whereas item-level answer change is expected to depend on it. No fixed-temperature run was made, so the share of answer change due to sampling is unknown; this is a limitation. Sampling and item ambiguity are, however, not exclusive: change was not item-independent: OpenAI models’ change concentrated on items Anthropic models found hard ($\rho = -.43$), as sampling from a spread answer distribution on an ambiguous item would produce. At default settings, answer change therefore marks items on which a model’s answers are spread, which a single run cannot reveal. A fixed-temperature comparison would also be partial: temperature 0 does not guarantee identical outputs (Ouyang et al. 2025), and some endpoints (e.g. GPT-5) accept only their default temperature. Of all requests, 99.9% returned a parsable answer; the rest were treated as missing. The five requests for an item were sent over a median 14 s. For the item-retention rule, response proportions were averaged over the 42 model–condition combinations (21 models × two conditions) with equal weight. All 7,920 raw responses, including those of the excluded endpoint, and the analysis scripts are in the code repository.

| Model | Developer | Acc. (%) | Score /36 | Change (%) |
|---|---|---|---|---|
| Claude Fable 5.1 | Anthropic | 87.2 | 31.4 | 5.6 |
| Claude Fable 5 | Anthropic | 83.6 | 30.1 | 9.7 |
| Claude Opus 4.8 | Anthropic | 83.6 | 30.1 | 6.9 |
| GPT-4o | OpenAI | 83.1 | 29.9 | 11.1 |
| GPT-5.1 | OpenAI | 81.1 | 29.2 | 22.2 |
| GPT-4.1 | OpenAI | 80.6 | 29.0 | 13.9 |
| Claude Opus 5 | Anthropic | 80.6 | 29.0 | 8.3 |
| GPT-5.6-sol | OpenAI | 79.7 | 28.7 | 25.0 |
| Claude Opus 4.1 | Anthropic | 79.7 | 28.7 | 5.6 |
| GPT-5.5 | OpenAI | 78.6 | 28.3 | 25.0 |
| Claude Opus 4.5 | Anthropic | 76.4 | 27.5 | 2.8 |
| Claude Sonnet 4.6 | Anthropic | 75.6 | 27.2 | 4.2 |
| GPT-5.4 | OpenAI | 75.0 | 27.0 | 22.2 |
| GPT-5 | OpenAI | 73.6 | 26.5 | 33.3 |
| Claude Opus 4.7 | Anthropic | 71.4 | 25.7 | 5.6 |
| Claude Opus 4.6 | Anthropic | 70.6 | 25.4 | 1.4 |
| Claude Sonnet 4.5 | Anthropic | 70.6 | 25.4 | 4.2 |
| GPT-5.2 | OpenAI | 62.8 | 22.6 | 30.6 |
| Claude Haiku 4.5 | Anthropic | 62.5 | 22.5 | 9.7 |
| Llama 4 Maverick | Meta | 55.3 | 19.9 | 16.7 |
| Gemma 3 12B | Google | 46.1 | 16.6 | 5.6 |

Table A1: Accuracy (Acc.) and answer change (Change) by model, pooled over the two definition conditions. Accuracy is the percentage of the 36 items answered with the target word, averaged over five requests; answer change is the percentage of items whose answer changed at least once across the five requests, averaged over conditions. OpenAI models were accessed through Azure OpenAI and all others through Databricks. Within developers, accuracy and answer change were not reliably related in the 11 Anthropic models ($\rho = .32$, $p = .32$); in the eight OpenAI models, more accurate models changed fewer answers ($\rho = -.83$, $p = .014$), partly because the two GPT-4 models were among the most accurate and were the least changeable (Appendix B). Adult mean: 26.2 of 36 (SD 3.6; Baron-Cohen et al. 2001).

# Appendix B: Exploratory Analyses

These analyses were run after the main analyses, with the analysis scripts provided with the code (20,000 bootstrap resamples of models for run-level statistics, 2,000 for other resampling; two-sided unless stated). Random procedures use fixed seeds in the scripts, so results repeat exactly. The equivalence bounds (±1.8 items) are half the adult SD. Run-level accuracy: the absolute-agreement intraclass correlation of model scores across the five runs, ICC(2,1), was .97 (95% CI .91 to .99), and the SD of a model’s score across runs averaged 0.6 items, against an SD of 3.7 items between models; a model’s best and worst runs differed by 1.4 to 8.3 percentage points (median 2.8); model rankings agreed across the ten pairs of runs (Kendall $\tau_b$ .81 to .93, mean .86); GPT-5 and GPT-5.4 were the only models with runs on both sides of the adult mean. For comparison, people’s RMET totals have a one-year test–retest ICC of .63 (Fernández-Abascal et al. 2013). Without item-level human retest data, answer change cannot be called higher or lower than people’s; it shows that a single run is not a fixed answer. Answer change measured as the share of differing answer pairs ranged from 0.6% to 16.8% (GPT-5) and ranked models like the any-change measure ($\rho = .98$). The bootstrap 95% CI for the correlation between accuracy and answer change was −.37 to .43. Among the six GPT-5 models (GPT-4o and GPT-4.1 excluded), accuracy and answer change correlated at $\rho = -.68$ ($p = .16$).

Item level: with all models pooled, item accuracy and answer change correlated at $\rho = -.78$ (Anthropic models only −.68, OpenAI only −.87), and items failing the retention rule changed in 21.4% vs 9.0% of cells, but these values are inflated because a cell with both correct and incorrect answers counts as changed; the cross-developer values avoid this: OpenAI models changed answers more on items that Anthropic models found difficult ($\rho = -.43$, $p = .008$), but not the reverse ($\rho = -.07$, $p = .67$; Figure A1). Counted per wrong answer rather than per cell, 71.7% of the 1,952 wrong answers came from cells with the same wrong word in every request. Shared wrong words: when two models both erred on an item, the probability that they chose the same wrong word was .67 for models from the same developer and .52 for models from different developers. Because this pooled contrast could reflect which items each pair erred on, pairs were also compared within items: in each of the 51 item–condition units containing both kinds of pair, same-developer agreement on wrong words exceeded different-developer agreement by .167 on average (95% CI .073 to .260, bootstrap over units; one-sided $p = .0005$ from 2,000 permutations of developer labels across models). Human foil baseline: in the largest sample with posted response-level data (Higgins et al. 2026; $n = 9{,}267$), the share of each foil among people’s wrong answers gives the agreement expected if two models chose wrong words as often as people do; weighted like the observed value (2,158 erring pairs in 66 item–condition units), it was .43, against .58 observed (difference .15, 95% CI .06 to .24, bootstrap over items). In a second sample ($n = 1{,}112$; item 3 excluded, as its responses follow a different option order) it was .48, against .58. Both one-sided $p$ values for shared wrong words come from 2,000 permutations that relabelled the three wrong words at random within each model’s cell, which keeps each model’s own consistency; .0005 is the smallest $p$ attainable. Item-retention rule: 9 items failed with Anthropic models only and 10 with OpenAI models only (5 with both), 10 without and 13 with definitions, and 10 to 12 when each model was left out in turn; counting per developer avoids treating related models as independent. All 11 failing items had a foil above 25%, and six of them also had fewer than 50% target responses. Human item baseline: of the five items that failed the consensus criteria in more than one of nine large adult samples (items 10, 17, 19, 23 and 25; Higgins et al. 2026), four also failed in models; with 11 of 36 items failing, 1.5 would be expected by chance (one-sided hypergeometric $p = .023$). Item 23 passed in models (target .79, top foil .21). Bootstrap over models (2,000 resamples): 11 failing items (95% interval 9 to 15); 6 items failed in at least 95% of resamples. Shared wrong words by relatedness: same model family (Claude Fable, Haiku, Opus, Sonnet; GPT-4, GPT-5) .70, same developer but other family .63, different developers .52 (family vs other family, one-sided permutation $p = .009$; other family vs different developers, $p = .0005$). Bootstrap 95% CIs over models (2,000 resamples, a model never paired with itself): stable errors .48 to .70; shared wrong words .52 to .65; same minus different developer .04 to .25. These intervals show how much the results depend on which models are included (sensitivity), not inference to all LLMs. Order and time: the first request for an item was 1.1 percentage points less often correct than later ones ($p = .015$), so runs are not fully exchangeable; for 17 models also tested in June 2026, mean accuracy changed by 1.1 points by September ($p = .14$). Item patterns (script provided with the code): one foil drew more answers than the target on items 35 (.09 vs .59), 2 (.41 vs .46) and 10 (.44 vs .47); developers’ accuracy differed by more than 40 points on items 8, 10, 17, 20, 25, 27 and 33 (e.g. item 33: OpenAI 100%, Anthropic 30%). Definitions barely changed accuracy (74.2% vs 74.1%) and slightly increased answer change (11.2% to 14.4%); because they always came second, this contrast is descriptive. Developer differences (main analyses): OpenAI endpoints (Azure) changed answers more often than Anthropic endpoints (Databricks; 22.9% vs 5.8%, $p = .0002$), and fewer of their cells with a wrong answer repeated the same wrong word (34% vs 77%). Because each developer’s models were reached through one platform and default values were not recorded, these differences may reflect serving as well as the models. Platform alone did not set these values: answer change ranged from 11.1% to 33.3% within Azure and from 1.4% to 16.7% within Databricks, and models from different developers on the same platform chose the same wrong word less often (45%) than models from different developers on different platforms (53%), although every same-platform pair included Gemma 3 12B or Llama 4 Maverick, the two least accurate models. Without the Google and Meta models ($n = 19$), answer change ranged from 1.4% to 33.3%, 56% of cells with a wrong answer were stable, models that both erred chose the same wrong word 61% of the time, and 10 items failed the retention rule, including four of the five that fail repeatedly in people.

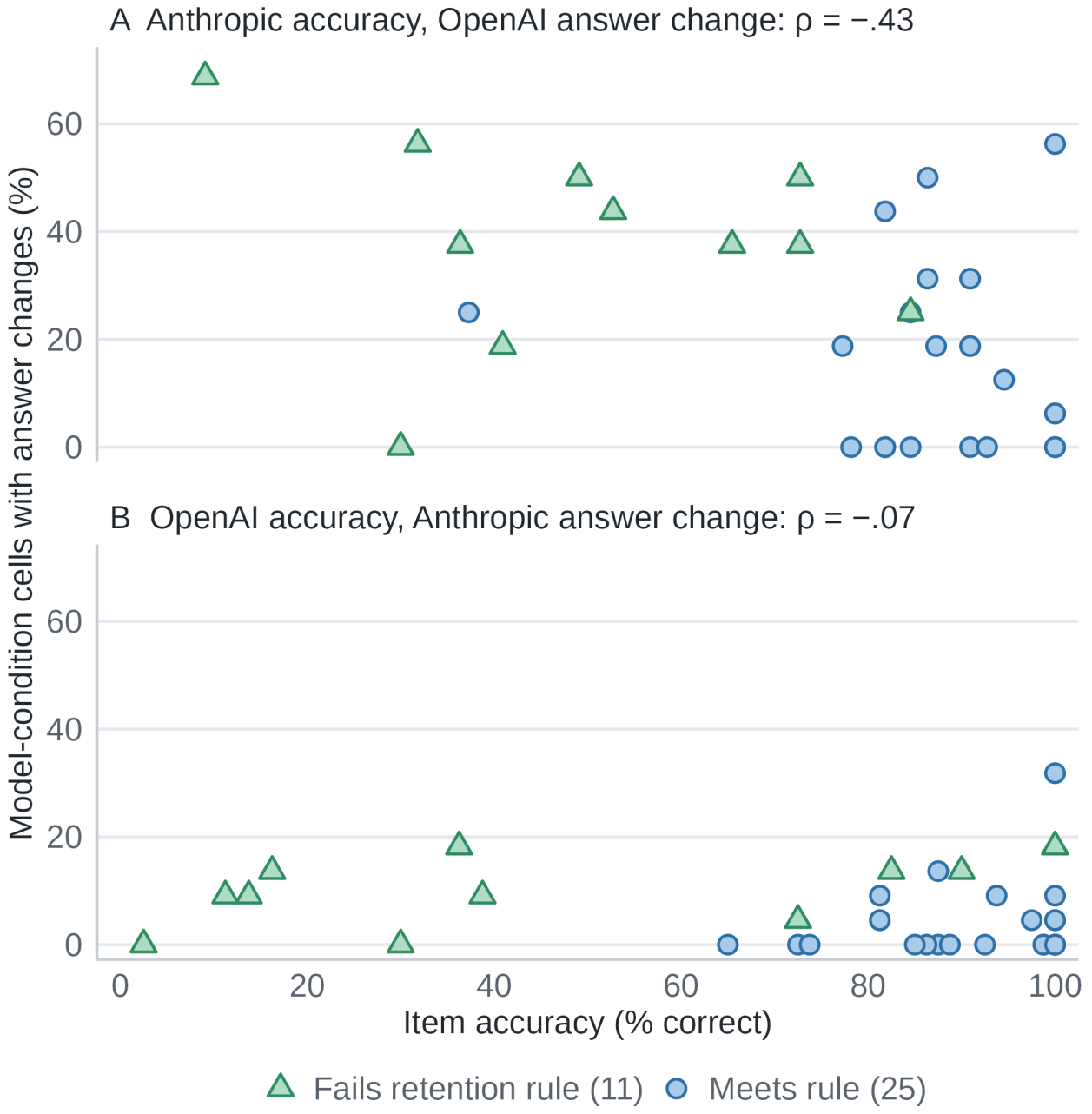

Figure A1: Item accuracy in one developer’s models against the percentage of the other developer’s model–condition cells whose answer changed across the five requests, for the 36 RMET items (A: Anthropic accuracy, OpenAI answer change; B: the reverse). Using different models for the two measures avoids the built-in link between them. Triangles mark the 11 items that would fail the original retention rule (all models).

## Acknowledgements

JK is supported by Charles Perkins Centre’s Jennie Mackenzie Research Fund.

## References

Akben, M.; Gude, V.; and Ajjan, H. 2025. Silicon Minds versus Human Hearts: The Wisdom of Crowds Beats the Wisdom of AI in Emotion Recognition. arXiv:2508.08830.

Baron-Cohen, S.; Wheelwright, S.; Hill, J.; Raste, Y.; and Plumb, I. 2001. The “Reading the Mind in the Eyes” Test Revised Version: A Study with Normal Adults, and Adults with Asperger Syndrome or High-Functioning Autism. *Journal of Child Psychology and Psychiatry*, 42(2): 241–251. doi.org/10.1111/1469-7610.00715.

Binz, M.; and Schulz, E. 2023. Using Cognitive Psychology to Understand GPT-3. *Proceedings of the National Academy of Sciences*, 120(6): e2218523120. doi.org/10.1073/pnas.2218523120.

Demszky, D.; Yang, D.; Yeager, D. S.; Bryan, C. J.; Clapper, M.; Chandhok, S.; Eichstaedt, J. C.; Hecht, C.; Jamieson, J.; Johnson, M.; Jones, M.; Krettek-Cobb, D.; Lai, L.; JonesMitchell, N.; Ong, D. C.; Dweck, C. S.; Gross, J. J.; and Pennebaker, J. W. 2023. Using Large Language Models in Psychology. *Nature Reviews Psychology*, 2: 688–701. doi.org/10.1038/s44159-023-00241-5.

Dentella, V.; Günther, F.; Murphy, E.; Marcus, G.; and Leivada, E. 2024. Testing AI on Language Comprehension Tasks Reveals Insensitivity to Underlying Meaning. *Scientific Reports*, 14: 28083. doi.org/10.1038/s41598-024-79531-8.

Elyoseph, Z.; Refoua, E.; Asraf, K.; Lvovsky, M.; Shimoni, Y.; and Hadar-Shoval, D. 2024. Capacity of Generative AI to Interpret Human Emotions from Visual and Textual Data: Pilot Evaluation Study. *JMIR Mental Health*, 11: e54369. doi.org/10.2196/54369.

Fernández-Abascal, E. G.; Cabello, R.; Fernández-Berrocal, P.; and Baron-Cohen, S. 2013. Test-Retest Reliability of the “Reading the Mind in the Eyes” Test: A One-Year Follow-Up Study. *Molecular Autism*, 4: 33. doi.org/10.1186/2040-2392-4-33.

Goel, S.; Strüber, J.; Auzina, I. A.; Chandra, K. K.; Kumaraguru, P.; Kiela, D.; Prabhu, A.; Bethge, M.; and Geiping, J. 2025. Great Models Think Alike and This Undermines AI Oversight. In Proceedings of the 42nd International Conference on Machine Learning, PMLR 267: 19621–19678.

Heyes, C. M. 1998. Theory of Mind in Nonhuman Primates. *Behavioral and Brain Sciences*, 21(1): 101–114. doi.org/10.1017/S0140525X98000703.

Higgins, W. C.; Ross, R. M.; Langdon, R.; and Polito, V. 2023. The “Reading the Mind in the Eyes” Test Shows Poor Psychometric Properties in a Large, Demographically Representative U.S. Sample. *Assessment*, 30(6): 1777–1789. doi.org/10.1177/10731911221124342.

Higgins, W. C.; Savalei, V.; Polito, V.; and Ross, R. M. 2026. Reading the Mind in the Eyes Test Scores Demonstrate Poor Structural Properties in Nine Large Non-Clinical Samples. *Assessment*, 33(2): 204–220. doi.org/10.1177/10731911251328604.

Khorashad, B. S.; Baron-Cohen, S.; Roshan, G. M.; Kazemian, M.; Khazai, L.; Aghili, Z.; Talaei, A.; and Afkhamizadeh, M. 2015. The “Reading the Mind in the Eyes” Test: Investigation of Psychometric Properties and Test–Retest Reliability of the Persian Version. *Journal of Autism and Developmental Disorders*, 45(9): 2651–2666. doi.org/10.1007/s10803-015-2427-4.

Kim, E. M.; Garg, A.; Peng, K.; and Garg, N. 2025. Correlated Errors in Large Language Models. In Proceedings of the 42nd International Conference on Machine Learning, PMLR 267: 30038–30066.

Lakens, D. 2017. Equivalence Tests: A Practical Primer for t Tests, Correlations, and Meta-Analyses. *Social Psychological and Personality Science*, 8(4): 355–362. doi.org/10.1177/1948550617697177.

Li, L.; Teng, Y.; Wang, Y.; and Hu, X. 2026. Understanding Large Language Models Demands Distinguishing Human Projection from Machine Cognition. *Communications Psychology*, 4: 108. doi.org/10.1038/s44271-026-00508-6.

Nencheva, M. L.; Tamir, D. I.; and Lew-Williams, C. 2023. Caregiver Speech Predicts the Emergence of Children’s Emotion Vocabulary. *Child Development*, 94(3): 585–602. doi.org/10.1111/cdev.13897.

Oakley, B. F. M.; Brewer, R.; Bird, G.; and Catmur, C. 2016. Theory of Mind Is Not Theory of Emotion: A Cautionary Note on the Reading the Mind in the Eyes Test. *Journal of Abnormal Psychology*, 125(6): 818–823. doi.org/10.1037/abn0000182.

Ouyang, S.; Zhang, J. M.; Harman, M.; and Wang, M. 2025. An Empirical Study of the Non-Determinism of ChatGPT in Code Generation. *ACM Transactions on Software Engineering and Methodology*, 34(2): 1–28. doi.org/10.1145/3697010.

Premack, D.; and Woodruff, G. 1978. Does the Chimpanzee Have a Theory of Mind? *Behavioral and Brain Sciences*, 1(4): 515–526. doi.org/10.1017/S0140525X00076512.

Renze, M.; and Guven, E. 2024. The Effect of Sampling Temperature on Problem Solving in Large Language Models. In Findings of the Association for Computational Linguistics: EMNLP 2024, 7346–7356. Miami, Florida, USA: Association for Computational Linguistics. doi.org/10.18653/v1/2024.findings-emnlp.432.

Röttger, P.; Hofmann, V.; Pyatkin, V.; Hinck, M.; Kirk, H. R.; Schütze, H.; and Hovy, D. 2024. Political Compass or Spinning Arrow? Towards More Meaningful Evaluations for Values and Opinions in Large Language Models. In Proceedings of the 62nd Annual Meeting of the Association for Computational Linguistics (Volume 1: Long Papers), 15295–15311. Bangkok, Thailand: Association for Computational Linguistics. doi.org/10.18653/v1/2024.acl-long.816.

Ruffman, T.; Slade, L.; and Crowe, E. 2002. The Relation between Children’s and Mothers’ Mental State Language and Theory-of-Mind Understanding. *Child Development*, 73(3): 734–751. doi.org/10.1111/1467-8624.00435.

Shrout, P. E.; and Fleiss, J. L. 1979. Intraclass Correlations: Uses in Assessing Rater Reliability. *Psychological Bulletin*, 86(2): 420–428. doi.org/10.1037/0033-2909.86.2.420.

Shu, B.; Zhang, L.; Choi, M.; Dunagan, L.; Logeswaran, L.; Lee, M.; Card, D.; and Jurgens, D. 2024. You Don’t Need a Personality Test to Know These Models Are Unreliable: Assessing the Reliability of Large Language Models on Psychometric Instruments. In Proceedings of the 2024 Conference of the North American Chapter of the Association for Computational Linguistics: Human Language Technologies (Volume 1: Long Papers), 5263–5281. Mexico City, Mexico: Association for Computational Linguistics. doi.org/10.18653/v1/2024.naacl-long.295.

Strachan, J. W. A.; Albergo, D.; Borghini, G.; Pansardi, O.; Scaliti, E.; Gupta, S.; Saxena, K.; Rufo, A.; Panzeri, S.; Manzi, G.; Graziano, M. S. A.; and Becchio, C. 2024. Testing Theory of Mind in Large Language Models and Humans. *Nature Human Behaviour*, 8(7): 1285–1295. doi.org/10.1038/s41562-024-01882-z.

Strachan, J. W. A.; Pansardi, O.; Celotto, M.; Scaliti, E.; Saxena, K.; Yi, C.; Manzi, F.; Rufo, A.; Manzi, G.; Graziano, M. S. A.; Panzeri, S.; and Becchio, C. 2026. GPT-4o Reads the Mind in the Eyes. *Computers in Human Behavior*, 181: 108992. doi.org/10.1016/j.chb.2026.108992.

Wang, L.; Chen, X.; Deng, X. W.; Wen, H.; You, M. K.; Liu, W. Z.; Li, Q.; and Li, J. 2024. Prompt Engineering in Consistency and Reliability with the Evidence-Based Guideline for LLMs. *npj Digital Medicine*, 7: 41. doi.org/10.1038/s41746-024-01029-4.

Ye, H.; Jin, J.; Xie, Y.; Zhang, X.; and Song, G. 2026. Large Language Model Psychometrics: A Systematic Review of Evaluation, Validation, and Enhancement. arXiv:2505.08245v3.

Zaller, J.; and Feldman, S. 1992. A Simple Theory of the Survey Response: Answering Questions versus Revealing Preferences. *American Journal of Political Science*, 36(3): 579–616. doi.org/10.2307/2111583.